\documentclass[conference]{IEEEtran} 
\usepackage{cite}
\usepackage{amsmath,amssymb,amsfonts}
\usepackage{algorithmic}
\usepackage{graphicx}
\usepackage{textcomp}
\usepackage{xcolor}
\usepackage{placeins}
\usepackage{times}    
\usepackage{xspace}
\usepackage{booktabs} 
\usepackage{caption}
\usepackage{url}
\newcommand{\norm}[1]{\left\lVert #1 \right\rVert}
\newcommand{\smalltable}{\small}

\begin{document}
\makeatletter
\title{Rev3R: The Geometry of Native Corrections in Frozen 3D Models}

\author{\IEEEauthorblockN{1\textsuperscript{st} Youjian Chen}
\IEEEauthorblockA{\textit{College of Mechatronics and Control Engineering} \\
\textit{Shenzhen University} \\
Shenzhen 518060, China \\
}
\and
\IEEEauthorblockN{2\textsuperscript{nd}Yilin Zhang}
\IEEEauthorblockA{\textit{College of Mechatronics and Control Engineering} \\
\textit{Shenzhen University}\\
Shenzhen 518060, China \\
}
\and
\IEEEauthorblockN{3\textsuperscript{nd}Yuanfeng Wang}
\IEEEauthorblockA{
\textit{Quantum Science Center of Guangdong-Hong Kong-Macao Greater Bay Area} \\
Shenzhen 518060, China \\
Email: wangyuanfeng@quantumsc.cn
}
\and
\IEEEauthorblockN{4\textsuperscript{nd}Qi Qin}
\IEEEauthorblockA{
\textit{Department of systems engineering}\\
\textit{City University of Hong Kong}\\
Hong Kong, China \\
Email: qiqin32@cityu.edu.hk
}
}
\maketitle
\begin{figure*}[t]
\centering
\includegraphics[width=\linewidth]{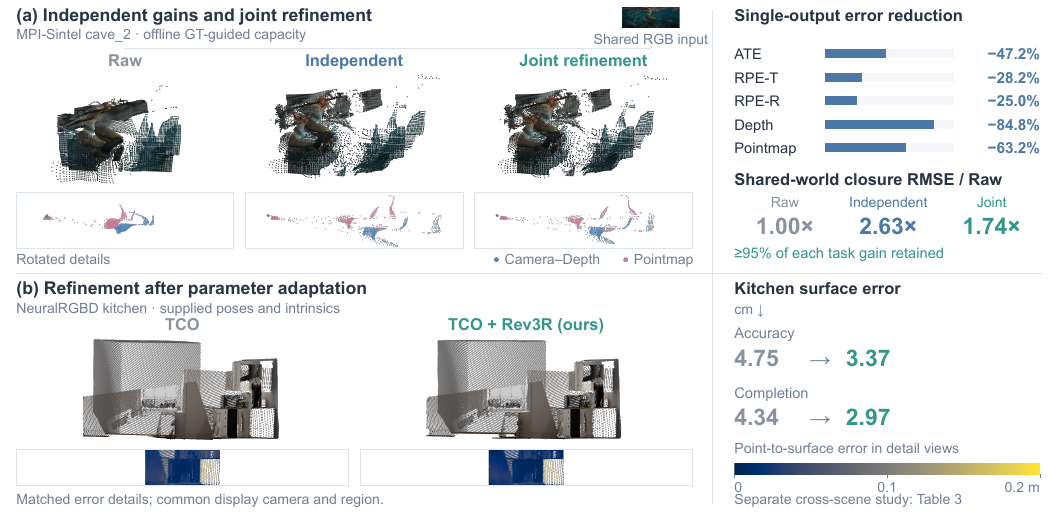}
\captionof{figure}{\textbf{More accurate heads can produce less coherent 3D geometry.} (a) Offline GT-guided corrections of camera ($F_{\rm W}$), depth, and pointmap reduce five task errors by $25.02\%$--$84.81\%$ under their task-specific alignments, yet raise shared-world closure RMSE to $2.63\times$ Raw. Joint refinement lowers it to $1.74\times$ while retaining at least $95\%$ of each independent gain. Geometry shows frame 25 with matched pixels and display camera; metrics summarize all sixteen frames. (b) Rev3R refines frozen camera-head inputs after 40 TCO updates using pose and intrinsic priors (kitchen, seed3401, up to 80 L-BFGS-B iterations). Errors describe this scene; clouds use per-output registration and a common display camera. Table~\ref{tab:application}a evaluates a separate Adam experiment across nine scenes and three seeds.}
\label{fig:motivation}
\end{figure*}

\begin{abstract}
Feed-forward 3D models predict cameras, depth maps, and point maps that describe the same scene. We show that improving each output can nevertheless increase their disagreement in a shared 3D world. Rev3R studies this gap through bounded input corrections to frozen prediction heads. We quantify native correction capacity, derive a finite-box certificate of feasible first-order common descent, and decompose squared cross-output disagreement into physical displacement interactions. This analysis separates task accuracy, feasible motion, and geometric compatibility. We further minimize disagreement subject to retaining individual task gains. In an offline GT-guided sixteen-frame diagnostic, independent corrections reduce all five task errors by 25.02\%--84.81\% yet increase 3D closure RMSE to 2.63 times the uncorrected output. Quality-constrained refinement reduces this ratio to 1.74 while preserving at least 95\% of each gain. Depth--pointmap interactions partially compensate individual closure increments in all 13 ETH3D scenes under scene-specific evaluation coordinates. In a separate prior-conditioned comparison on nine NeuralRGBD scenes, holding supplied cameras fixed during dense refinement reduces surface accuracy and completion errors by 35.23\% and 36.76\% relative to Raw, whereas joint camera--dense correction remains near the uncorrected baseline. These results connect the geometry of native corrections to cross-output compatibility and the choice of refinement variables.

\end{abstract}
\section{Introduction}
Feed-forward 3D foundation models recover camera parameters, depth maps, and point maps from images in a single network~\cite{vggt,streamvggt}. These outputs describe one scene: unprojecting depth with a predicted camera should recover the directly predicted 3D points. A correction should therefore improve task accuracy while keeping these two descriptions of the scene in agreement. Yet independent GT-guided head corrections in Figure~\ref{fig:motivation} reduces all five task errors by $25.02\%$--$84.81\%$, while increasing their shared-world disagreement to $2.63\times$ Raw. Each task uses its declared alignment convention; agreement between outputs requires a shared coordinate frame. We call the separately evaluated errors \emph{single-output task errors}, and the pixel-wise camera--depth versus pointmap discrepancy in one world frame the \emph{cross-output 3D consistency error}. This divergence motivates our question: how can corrections improve individual predictions and their shared 3D geometry together?

Existing refinement methods exploit complementary information. TCO adapts a shared decoder using camera or depth priors and cross-view rendering losses~\cite{tco}; Self-Geometry uses image correspondences and explicit geometric constraints~\cite{selfgeometry}; streaming methods regulate persistent state updates~\cite{ttt3r,recal3r,filt3r}. These approaches establish how geometric information can guide refinement. Understanding the example above also requires tracing how a permitted change passes through each prediction head and how the resulting geometric displacements interact.

We introduce \textbf{Rev3R}, a geometric framework for analyzing and optimizing input corrections to frozen 3D prediction heads. Rev3R adds a bounded residual to a head's input and recomputes geometry through that same head. We call this a \emph{native correction}: the backbone, head weights, and causal history remain fixed. This common interface lets us measure which geometric changes the existing model can produce and optimize them under task-quality and cross-output consistency constraints.

Three constraints explain why this correction problem is difficult. An accurate output may require an input change outside the allowed range. Within that range, a feasible direction that reduces one task error can increase another. Even when every task improves, the camera--depth and pointmap outputs can move apart. Rev3R makes these constraints measurable: bounded searches quantify reachable task improvements; a finite-box certificate identifies feasible common-descent directions; and a physical interaction decomposition explains how the heads' displacements compensate for or amplify geometric disagreement. The head's normalization and derivatives connect the input constraints to these physical changes.

The interaction analysis explains how independently improved heads move apart (Figure~2). A joint refinement then minimizes this disagreement while retaining at least $95\%$ of each independently obtained task gain, reducing the consistency ratio from $2.63$ to $1.74$ (Figure~\ref{fig:motivation}a). Table~1 measures capacity and executable directions. On nine NeuralRGBD sequences~\cite{neuralrgbd}, comparisons of correction variables connect this analysis to surface reconstruction (Table~2). A separate application adds Rev3R camera-input refinement after TCO adaptation, using supplied pose and intrinsic priors with the existing depth maps to refine the reconstructed surface (Figure~\ref{fig:motivation}b, Table~3).

Our contributions are threefold:
\begin{itemize}\setlength{\itemsep}{1pt}\setlength{\parskip}{0pt}
\item \textbf{Frozen-head correctability.} We establish attainable task improvements through bounded input searches in a fixed prediction head, and separate reachable outputs from the objective used to recover them. Objective, random-action, and reduced-dimension controls separate useful directions from action magnitude and search capacity.
\item \textbf{Executable joint improvement.} We characterize normalization equivalence and derive an exact first-order common-descent certificate over the finite action box with accumulated bounds. Matched physical-displacement interventions connect the certificate to actual head outputs.
\item \textbf{3D consistency across outputs.} We derive the physical interactions behind camera--depth--point disagreement and characterize directions that preserve the cross-output residual to first order. Eight-corner experiments across thirteen scenes and gain-preserving refinement show when independent gains combine and when they conflict.
\end{itemize}

\section{Related Work}
\noindent\paragraph*{Feed-forward 3D reconstruction.}
DUSt3R and MASt3R represent geometry with point maps and learned correspondences~\cite{dust3r,mastr3r}. VGGT jointly predicts cameras, depth, points, and tracks, and its original analysis compares directly predicted points with points derived from camera and depth~\cite{vggt}. StreamVGGT and CUT3R extend this to causal or recurrent processing~\cite{streamvggt,cut3r}; MapAnything, VGGT-$\Omega$, and Anchor3R study metric geometry, derived outputs, and transient anchors~\cite{mapanything,vggtomega,anchor3r}. We examine how such heads respond to bounded interventions and how their refined outputs interact.

\noindent\paragraph*{Geometric refinement and test-time adaptation.}
Bundle adjustment optimizes explicit geometric variables, while MASt3R-SLAM and VGGT-SLAM integrate learned predictions into mapping~\cite{ba,mastrslam,vggtslamtwo}. TCO adapts the shared decoder with LoRA using modality priors and rendering losses, and reports reconstruction degradation when prediction-head weights are also updated~\cite[Table~6]{tco}. Self-Geometry uses correspondence-based multi-view and epipolar constraints with gradient disentanglement~\cite{selfgeometry}. QVGGT uses geometric relations during quantization~\cite{qvggt}; TTT3R, ReCal3R, and FILT3R study state updates in streaming reconstruction~\cite{ttt3r,recal3r,filt3r}. These works establish the value of geometric information during refinement; our head-input intervention permits a complementary analysis of attainable outputs, feasible motion, and coupling.

\noindent\paragraph*{Multi-objective optimization and model analysis.}
Common descent and convex combinations of task gradients are classical in multicriteria optimization~\cite{fliege,mgda}, and CAGrad balances average progress with worst-task improvement~\cite{cagrad}. We use a max--min objective over the actual finite velocity box, accounting for active bounds and the physical response of the head. Internal analysis can also guide reconstruction: outlier-view rejection in VGGT derives a filtering rule from its representations~\cite{outlier}. Here, derivatives and interactions explain task improvement and geometric compatibility.

\noindent\paragraph*{Position of this work.}
Prior methods choose a parameter subset, an output loss, or a persistent state to update. Rev3R uses bounded native inputs to measure attainable outputs and their physical motion. By isolating each frozen readout, it links correction capacity to the geometric interactions of the resulting outputs.

\section{Method}
\label{sec:method}
Rev3R operates on the original prediction heads. Given frozen features, it constructs bounded input perturbations, uses the head derivatives to search for task-effective changes, and evaluates the resulting camera--depth--point geometry in one world frame. Appendix~U illustrates the interface and the constraints on its physical response.

\subsection{Correcting the Frozen Readout}
\label{sec:geometry}
Let $z_h$ be the saved input features of head $H_h$, for $h\in\{C,D,P\}$ denoting camera, depth, and pointmap. A linear injection $\iota_h$ places a residual $a_h$ in that head's input copy:
\begin{equation}
Y_h(a_h)=H_h(z_h+\iota_h(a_h)),\qquad
 a_h\in\mathcal{A}_h=[-b_h,b_h]^{d_h}.
\label{eq:readout}
\end{equation}
The camera residual modifies a saved camera token; dense residuals modify patch features at four layers, before each head's input LayerNorm. The other heads retain their original features and histories. We use $b_C=0.2$ and $b_D=b_P=0.05$. On the controlled sixteen-frame segment, the camera action has $32{,}768$ coordinates and each dense action has $72{,}744{,}960$; Appendix~A specifies the input tensors. The corresponding reachable outputs are
\begin{equation}
NCR_h(z_h,\mathcal{A}_h)=\{Y_h(a_h):a_h\in\mathcal{A}_h\}.
\label{eq:ncr}
\end{equation}
For a single-output task error $E_j$, we report normalized error $q_j(a)=E_j(Y(a))/E_j(Y(0))$ and reduction $G_j=1-q_j$. Camera ATE is the standard absolute trajectory error after Sim(3) trajectory alignment; RPE-T is adjacent-frame relative pose translation error. Both use the same output trajectory. Their joint target margin is
\begin{equation}
\begin{aligned}
m_\kappa(a)&=\min_{j\in\{A,T\}}\{G_j(a)-\kappa_j\},\\
(\kappa_A,\kappa_T)&=(0.30,0.20).
\end{aligned}
\label{eq:errorimage}
\end{equation}
These targets set a search preference; the reported outcomes are the original task errors. Each attained output supplies a lower bound on the best achievable margin in the action set.

\subsection{From Input Residuals to Physical Directions}
\noindent\paragraph*{Previous actions restrict later corrections.}
Our two-round action law averages bounded proposals, $a^{(1)}=u_1/2$ and $a^{(2)}=(u_1+u_2)/2$, with $u_1,u_2\in\mathcal{A}$. When both proposals are free, convexity gives $(\mathcal{A}+\mathcal{A})/2=\mathcal{A}$: the endpoint output set is unchanged. Fixing $u_1$ instead leaves
\begin{equation}
\mathcal{A}_f=f+\tfrac12\mathcal{A}\subseteq\mathcal{A},\qquad f=u_1/2.
\label{eq:conditional}
\end{equation}
This translated half-width box limits the remaining directions after fixing the first-round contribution $f$. Feasibility specifies which inputs can change; normalization and head sensitivity determine how those changes move geometry.

\noindent\paragraph*{Normalization identifies equivalent actions.}
For each token, $LN(x+\eta\mathbf1)=LN(x)$~\cite{layernorm}. The smallest infinity norm among channel-shifted representatives is therefore
\begin{equation}
\norm{[a]}_\infty
=\inf_\eta\norm{a+\eta\mathbf1}_\infty
=\tfrac12(\max_i a_i-\min_i a_i).
\label{eq:ln}
\end{equation}
Midrange centering attains this value. Thus a representative fits a symmetric radius-$b$ box precisely when its channel range is at most $2b$. The conditional box additionally requires the feasible shift interval derived in Appendix~E. The physical Jacobian describes the remaining motion beyond this normalization symmetry.

\noindent\paragraph*{Head sensitivity sets physical displacement.}
Let $\chi$ express an output in physical coordinates and $W\succeq0$ fix units and averaging. For the camera, $\chi$ contains center displacement and the rotation logarithm relative to the base; intrinsics are tracked separately. With $J=D_a(\chi\circ Y)$,
\begin{equation}
\begin{aligned}
M&=J^\top WJ,\\
D^2(a,\delta)&=\norm{\chi(Y(a+\delta))-\chi(Y(a))}_W^2.
\end{aligned}
\label{eq:pullback}
\end{equation}
Locally, $D^2=\delta^\top M\delta+O(\norm{\delta}^3)$. We use the actual head displacement when matching finite interventions; central probes check the local response. The spectrum and state dependence of $M$ quantify how an input-norm match maps to physical motion.

\subsection{Searching and Certifying Task-Improving Directions}
\noindent\paragraph*{Task-balanced frozen-head search.}
For offline GT-guided camera search, we minimize a smooth approximation of the worst target shortfall,
\begin{equation}
\tau_\beta(a)=\beta\log\sum_{j\in\{A,T\}}
\exp\!\big((q_j(a)+\kappa_j)/\beta\big),\quad\beta=0.025.
\label{eq:pn}
\end{equation}
It differs from $1-m_\kappa$ by at most $\beta\log2$. Projected Adam updates the native action using gradients through the frozen head. A trajectory-level cotangent is propagated through each frame's camera readout. At regular alignment states, ATE uses the derivative of the refitted optimal Sim(3)-aligned error, and translation RPE includes the derivative of the fitted scale. Dense search minimizes fixed-Raw-scale depth AbsRel or fixed-Raw-Sim(3) point error. The camera endpoint is selected by its joint task margin. Appendix~B gives the derivatives and optimization details.

\noindent\paragraph*{Finite-box certificate of first-order common descent.}
At action $a$, let $g_j=\nabla E_j(a)$ and choose unit-normalized task gradients $\widehat g_j=g_j/\norm{g_j}_2$ for nonzero gradients. Write the applicable action box as $[\ell,u]$. For a finite step cap $r>0$, define $V=[L_v,U_v]$ by
\begin{equation}
\begin{aligned}
L_{v,i}&=\max\{-1,(\ell_i-a_i)/r\},\\
U_{v,i}&=\min\{1,(u_i-a_i)/r\}.
\end{aligned}
\label{eq:finitebox}
\end{equation}
Every $a+sv$, $v\in V$, $s\in[0,r]$, stays in the relevant action box. The largest worst-task first-order improvement is
\begin{align}
\gamma^*&=\max_{v\in V}\min_j(-\widehat g_j^\top v)\nonumber\\
&=\min_{\lambda\in\Delta_m}\sum_i
\max\{-\bar g_iL_{v,i},-\bar g_iU_{v,i}\},\quad
\bar g&=\sum_j\lambda_j\widehat g_j.
\label{eq:dual}
\end{align}
Here $\Delta_m$ is the task-weight simplex. Minimax duality gives the equality after the normalization is chosen. A positive margin is equivalent to a feasible direction decreasing every task to first order. For two tasks, the dual is convex and piecewise linear in one variable; a sorted-breakpoint solve recovers the exact value and a primal direction, including solutions on box faces (Appendix~C).

A finite decrease follows when the task gradients are Lipschitz on the evaluated segment. For $\gamma^*>0$, let $\rho=\min_j\norm{g_j}_2>0$, let $\Lambda>0$ bound their Lipschitz constants, and take a maximizing $v^\star$. Setting
\begin{equation}
s=\min\!\left\{r,\frac{\gamma^*\rho}{\Lambda\norm{v^\star}_2^2}\right\},\label{eq:finitestep}
\end{equation}
$E_j(a)-E_j(a+sv^\star)\geq s\gamma^*\rho/2$
for every task makes the step restriction explicit. We use the margin to predict first-order behavior and measure the finite nonlinear gain by rerunning the original head.

\subsection{Composing Corrections in a Common World}
For world-to-camera transform $(R_C,t_C)$, intrinsics $K_C$, depth $d_D(u)$, and directly predicted world point $p_P(u)$, camera--depth unprojection gives
\begin{equation}
x_{CD}(u)=R_C^\top[d_D(u)K_C^{-1}\bar u-t_C].
\label{eq:unproject}
\end{equation}
Their disagreement is the cross-output 3D consistency residual. Choosing either Raw or corrected output from each head gives eight combinations $b=(b_C,b_D,b_P)$, with $0$ denoting Raw and $1$ corrected, evaluated on identical pixels $\Omega$:
\begin{equation}
e_b=\frac1{|\Omega|}\sum_{u\in\Omega}
\norm{x_{C_{b_C}D_{b_D}}(u)-p_{P_{b_P}}(u)}_2^2.
\label{eq:closure}
\end{equation}
All outputs keep one native world frame. We decompose MSE $e_b$; Figures~1--2 display the RMSE ratio $\sqrt{e_b/e_{000}}$. Closure measures agreement when these readouts are composed; surface accuracy and completion separately evaluate fidelity to the reference scene. The eight errors admit the exact decomposition
\begin{equation}
e_{111}-e_{000}=\sum_h I_h+\sum_{h<k}I_{hk}+I_{CDP},
\label{eq:interaction}
\end{equation}
For example. The pairwise terms identify the physical source of compensation. Let $x_{cd}$ denote the sampled camera--depth points, with $\Delta_Cx=x_{10}-x_{00}$, $\Delta_Dx=x_{01}-x_{00}$, and $\Delta_Pp=p_1-p_0$. For a fixed linear sampler,
\begin{equation}
\begin{aligned}
I_{CP}&=-2\langle\Delta_Cx,\Delta_Pp\rangle_\Omega,\\
I_{DP}&=-2\langle\Delta_Dx,\Delta_Pp\rangle_\Omega.
\end{aligned}
\label{eq:pairmain}
\end{equation}
Here $\langle\cdot,\cdot\rangle_\Omega$ averages point-wise inner products. Aligned displacements therefore compensate disagreement relative to the individual changes. The three-way term is
\begin{equation}
I_{CDP}=-2\langle\Delta_C\Delta_Dx,\Delta_Pp\rangle_\Omega.
\label{eq:triplemain}
\end{equation}
Here $\Delta_C\Delta_Dx=x_{11}-x_{10}-x_{01}+x_{00}$. This mixed displacement captures how changes in camera rotation and intrinsics alter the depth-to-world map; it vanishes for pure camera translation. The total closure change balances individual increments against these displacement interactions (Appendix~F).

The vector residual underlying this scalar loss also supplies a local compatibility constraint. Stack the actions and set $L=D_a\bar r$, where $\bar r$ is the pixel-wise consistency residual normalized by $\sqrt{|\Omega|}$. Imposing $Lv=0$ in Eq.~\eqref{eq:dual} gives margin $\gamma^*_{\rm world}\leq\gamma^*$. When this margin is positive, a feasible direction improves all selected task errors while preserving the current residual to first order. A consistency-reducing step satisfies $\bar r^\top Lv<0$. Appendix~F derives the constrained dual and the regularity conditions connecting tangent directions to coherent curves.

\noindent\paragraph*{A consistency penalty at exact agreement.} When the outputs already agree, $\bar r(a_0)=0$, the squared closure loss $e=\norm{\bar r}^2$ has $\nabla e(a_0)=0$ for every native interface. Adding a finite-weight consistency penalty therefore leaves the current gradient---and hence a matched fixed-step first-order update---unchanged, although that step may create second-order closure error. For a locally $K$-Lipschitz residual Jacobian, closure along a residual-tangent direction grows only quartically, $e(a_0+sv)\leq\tfrac14K^2s^4\norm v^4$; along other directions it grows quadratically. A first-order penalty cannot distinguish the two, whereas the tangent constraint $Lv=0$ can. Appendix~F gives the derivation.

\noindent\paragraph*{Reducing disagreement while retaining task gains.}
Let $a^\star$ be the independently corrected reference and $\mathcal J^+$ its improved task metrics. We minimize closure MSE normalized by Raw, $e_{\rm cl}(a)$, subject to
\begin{equation}
\begin{aligned}
\min_{a\in\mathcal{A}}\quad &e_{\rm cl}(a)\\
\text{s.t.}\quad &E_j(a)\leq E_j(a^\star)+0.05\,\Delta E_j^\star,\quad j\in\mathcal J^+,\\
&\Delta E_j^\star=E_j(0)-E_j(a^\star).
\end{aligned}
\label{eq:gainpreserve}
\end{equation}
The allowed error increase is $5\%$ of each Raw-to-reference gain. Local quadratic proposals undergo backtracking through the original heads against the nonlinear task bounds and closure decrease. This retains at least $95\%$ of each reference gain while reducing existing disagreement (Appendix~L.6).

\section{Experiments}
\label{sec:experiments}
\subsection{Tasks, Information, and Comparisons}
We first use GT-guided searches to measure reachable outputs, then test recovery using support-trained rules or supplied priors. We evaluate camera ATE and adjacent-frame RPE, depth AbsRel, pointmap RMSE, and surface accuracy/completion. The controlled StreamVGGT panel uses MPI-Sintel~\cite{sintel,sintelgeometry} \texttt{cave\_2} frames 17--32, fixed causal histories, and $210\times518$ dense outputs; camera metrics use trajectory Sim(3) alignment and evo~\cite{evo}. Additional dense results cover thirteen MPI-Sintel episodes in six environment groups and eight TUM Freiburg3 episodes from one environment~\cite{tumrgbd}; ETH3D~\cite{eth3d} provides thirteen scenes and 205 views; DTU~\cite{dtu} results on 22 objects use a fixed-pixel STL evaluation separate from official DTU MVS scores.

Support adaptation uses GT on frames 1--16 and freezes the learned rule afterwards; the Pose/K application exposes camera and intrinsic priors while surface targets enter only during evaluation. Within each comparison the parent, output support, and evaluator stay fixed, and head forwards and VJPs are counted separately. Appendix~G gives complete metrics and Appendix~L the cost accounting.

\subsection{How Much Can a Frozen Head Correct?}
\begin{table*}[t]
\centering\smalltable\setlength{\tabcolsep}{6pt}
\caption{\textbf{Native capacity and executable directions.} (a) Independent offline GT-guided searches on sixteen frames. Camera $F_{\rm R}$ uses a reference start and 64 updates; $F_0$ uses a zero start and 256 updates. Depth20 is one corrected tensor evaluated under three scale conventions; pointmap uses fixed Raw Sim(3).}
\label{tab:capacity}\label{tab:dense}
\begin{tabular}{lllrrr}\toprule
Head / candidate & Metric & Evaluation coordinates & Raw & Corrected & Reduction (\%)\\\midrule
Camera $F_{\rm R}$ & ATE (m) & $\operatorname{Sim}(3)$ & 0.3022 & 0.0512 & 83.07 \\
 & RPE-T (m) & $\operatorname{Sim}(3)$ & 0.2432 & 0.1166 & 52.06 \\
 & RPE-R (${}^\circ$) & $\operatorname{Sim}(3)$ & 1.7898 & 1.4912 & 16.68 \\
\midrule
Camera $F_0$@256 & ATE (m) & $\operatorname{Sim}(3)$ & 0.3022 & 0.0051 & 98.31 \\
 & RPE-T (m) & $\operatorname{Sim}(3)$ & 0.2432 & 0.0133 & 94.65 \\
\midrule
Depth20 & AbsRel & Raw-fixed scale & 0.5605 & 0.0851 & 84.81 \\
 & AbsRel & 10-step IRLS & 0.6759 & 0.0919 & 86.40 \\
 & RMSE (m) & 10-step IRLS & 11.4074 & 5.4020 & 52.64 \\
 & AbsRel & Native scale one & 0.9452 & 0.9537 & -0.89 \\
\midrule
Pointmap20 & RMSE (m) & Raw-fixed Sim(3) & 14.1414 & 5.2067 & 63.18 \\
\bottomrule\end{tabular}
\end{table*}

Table~\ref{tab:capacity} shows substantial GT-guided improvements from bounded input optimization with fixed head weights. Against the same native Raw output, bounded correction changes camera ATE from $0.3022$ to $0.0512$\,m ($83.07\%$), RPE-T from $0.2432$ to $0.1166$\,m ($52.06\%$), fixed-Raw-scale depth AbsRel from $0.5605$ to $0.0851$ ($84.81\%$), and fixed-Raw-Sim(3) pointmap RMSE from $14.141$ to $5.207$\,m ($63.18\%$). The native-scale depth score changes from $0.9452$ to $0.9537$ (a $0.89\%$ regression), showing that the recovered accuracy depends on the evaluation scale. Across the additional dense episodes, environment-equal MPI-Sintel reductions are $84.92\%$ for depth and $60.71\%$ for pointmap; the TUM means are $90.04\%$ and $76.51\%$.

The capacity witness $F_{\rm R}$ maximizes the joint margin, whereas the composition tuple uses $F_{\rm W}$ (private gains $47.16/28.22\%$, Table~S9), chosen independently of the other heads.

Increasing the search budget reveals further camera capacity: one zero-start continuation reaches ATE/RPE-T reductions of $39.46/21.71\%$, $48.61/30.40\%$, and $98.31/94.65\%$ at 64, 128, and 256 updates (Table~S30). At the 256-update endpoint norm, none of 256 random box-feasible actions meets the joint $30/20\%$ target; their best ATE reduction is $8.33\%$, separating task-directed correction from random use of the same input norm.

The matched objective--optimizer factorial shows why objective and update rule must be assessed together: sum--Adam strongly improves ATE but leaves RPE-T below target, while max--min--Adam produces a more balanced endpoint. Exact MGDA, weight sweeps, initialization sensitivity, reduced-dimension controls, and charged-call comparisons appear in Appendices~H--M.

\subsection{Which Improving Directions Can Be Executed?}
\begin{table*}[t]
\ContinuedFloat
\centering\smalltable
\caption{(continued) \textbf{(b) Matched local directions.} Six directions share a base, gradients, and pose6 displacement $D$ (camera center and rotation; intrinsics tracked separately). Positive $\Delta q$ denotes normalized error reduction; joint efficiency is $\min(\Delta q_A,\Delta q_T)/D$.}
\label{tab:directions}
\begin{tabular}{lrrr}\toprule
Direction & $\Delta q_A\!\times\!10^5$ & $\Delta q_T\!\times\!10^5$ & Joint efficiency\\\midrule
Mean & +55.367 & -3.535 & -0.10053\\
MGDA & +13.548 & +2.444 & +0.06962\\
Adam & +1.508 & +3.242 & +0.04297\\
Random & -9.322 & -6.038 & -0.26542\\
Box LP & +11.504 & +1.824 & +0.05196\\
Normalized sum & +52.369 & -1.729 & -0.04922\\
\bottomrule\end{tabular}
\end{table*}

At a fixed-first base, the two task gradients have cosine $-0.2335$, yet the feasible joint-improvement margin is $7.1247>0$, so the constrained box contains a direction improving both metrics even when the unconstrained gradients oppose one another; active bounds retain $32.23\%$ of the free margin at this same base and the finite-safe domain $31.51\%$ (Table~1; Appendix~U). At matched finite displacement, joint progress per pose6 dose is $+0.05196$ for the LP direction and $-0.04922$ for the projected normalized-gradient sum, with all six doses within $0.14\%$ of target.

The normalization and Jacobian controls explain why input norms alone are insufficient. A box-feasible channel shift changes coordinate-active frames from $1/16$ to $16/16$ while altering pose9 by at most $1.19\times10^{-7}$. Equal-norm probes along supported singular directions produce physical gain ratios of $2.74$--$3.71$, agreeing with the derivatives within $0.021\%$; the responsive subspace rotates by up to $23.15^\circ$ between tested states. At the same base MGDA has higher finite-dose efficiency than the LP ($0.06962$ versus $0.05196$) and the random direction is harmful ($-0.26542$): the LP certifies that an improvement direction exists, whereas finite efficiency is a different objective. Tables~S21 and S37--S38 give the direction controls, feasible finite differences, and matched sixteen-update recovery.

\subsection{When Do Single-Output Improvements Compose?}
\begin{figure*}[t]
\centering\includegraphics[width=\textwidth]{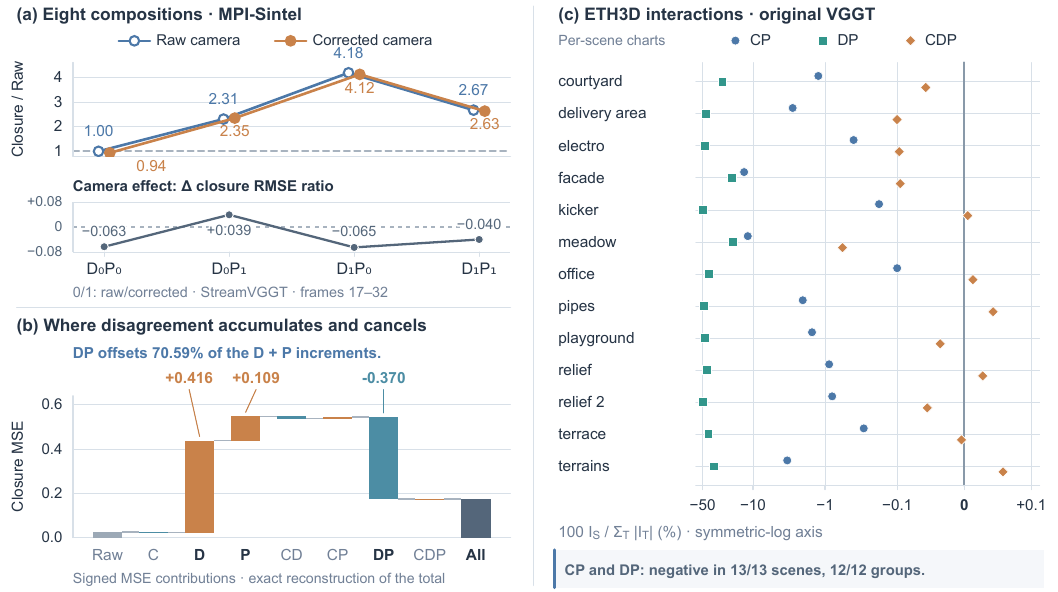}
\caption{\textbf{Cross-output 3D consistency reveals structured interaction.} (a,b) StreamVGGT on MPI-Sintel \texttt{cave\_2}, frames 17--32. (a) Eight compositions and the camera-induced difference in closure RMSE ratio. (b) Exact signed MSE decomposition: DP offsets $70.59\%$ of the D and P increments. (c) Original VGGT on thirteen ETH3D scenes in per-scene charts; signed coefficients normalized by $\sum_S|I_S|$. The decomposition is exact; interaction signs depend on the model, scene, and coordinates.}
\label{fig:interactions}
\end{figure*}

The tuple in Fig.~\ref{fig:motivation} improves every single-output task error and increases cross-output 3D consistency RMSE to $2.63\times$ Raw; its same-camera projection RMSE falls to $0.873\times$ Raw, illustrating insensitivity to disagreement along viewing rays. For the same camera output $F_{\rm W}$, independent Sim(3) fitting reduces ATE from $0.3022$ to $0.1597$\,m, whereas sharing the Raw-fitted transform gives $0.3912$\,m (Fig.~S6). Thus private task scores do not identify a more accurate common-world representative. The decomposition identifies compensation: the depth--pointmap term offsets $70.59\%$ of the two single-head increments, the camera further reduces dense-pair consistency RMSE by $1.49\%$, and the three-way term contributes $0.43\%$ of the net increase.

With original VGGT on thirteen ETH3D scenes, the camera--pointmap and depth--pointmap coefficients are negative in every scene under the per-scene evaluation charts; the three-way coefficient is positive in five and negative in eight. The controlled StreamVGGT example instead has a positive camera--pointmap term, illustrating the data/model dependence of interaction signs. Both signs remain negative in $12/12$ environment groups after merging the related relief captures. The depth--pointmap term removes a median $91.5\%$ of the two single-head closure increments, and the three-way term has median magnitude $0.05\%$ of the summed absolute coefficients. Single-output improvement coexists with worse 3D consistency in $10/13$ scenes; a common Raw-camera chart gives $7/13$, with three depth regressions, showing that coordinate choice affects the measured composition gap. On one matched 32-frame tuple, the full-correction consistency ratio is $0.941$ for VGGT and $1.699$ for StreamVGGT, reflecting dependence on model and state.

We next test a joint update constrained to retain single-output quality. Equation~\eqref{eq:gainpreserve} retains at least $95\%$ of each reference gain. The lowest-closure output reduces the induced disagreement from $2.629$ to $1.740$ times Raw with minimum retention $0.9505$. Uniform shrinkage and the tested fixed penalty reach $2.531$ and $2.629$, respectively (Table~S22). Across ETH3D only $3/13$ fixed eight-corner libraries contain an output meeting both $95\%$ retention and non-worsening consistency (Table~S39). Separately, full corrections across thirteen ETH3D scenes improve fused-surface accuracy/completion by $13.12/18.10\%$ while its 2\,cm F-score changes by $-0.89$ points (Table~S33).

\subsection{Recovering Corrections from Available Information}
\label{sec:information}
\noindent\paragraph*{Choosing correction variables.}
On nine NeuralRGBD scenes, we compare five interventions from one checkpoint using the same RGB inputs, Pose/K priors, and surface evaluator (Table~\ref{tab:configuration}). The depth/closure arm holds the supplied cameras fixed, while the joint arm optimizes the camera and dense head inputs.

\begin{table}[t]
\centering\smalltable\setlength{\tabcolsep}{3pt}
\caption{\textbf{Same-parent interventions.} Nine NeuralRGBD scenes, three seeds; errors in meters. Updated variables and readouts differ. Calls: maximum head/backbone forwards under a 260-call ceiling. (b) Fixed versus optimized cameras at two dense-step budgets.}
\label{tab:configuration}
\begin{tabular}{lrrrr}\toprule
(a) Arm & Acc.$\downarrow$ & Comp.$\downarrow$ & NC$\uparrow$ & Calls\\\midrule
Raw & .0510 & .0672 & .8851 & 3\\
Parameter TCO & .0355 & \textbf{.0355} & \textbf{.9027} & 186\\
Native joint & .0509 & .0668 & .8851 & 249\\
Camera-only & .0508 & .0669 & .8861 & 69\\
Depth/closure & \textbf{.0330} & .0425 & .8945 & 67\\\midrule
(b) Camera & Steps & Acc. & Comp. & \\\midrule
Prior-fixed & 30 & .0330 & .0425 & \\
Prior-fixed & 60 & .0332 & .0426 & \\
Co-optimized & 30 & .0509 & .0670 & \\
Co-optimized & 60 & .0509 & .0668 & \\
\bottomrule\end{tabular}
\end{table}

Holding the supplied cameras fixed during dense refinement reduces surface Accuracy/Completion errors by $35.23/36.76\%$, while joint and camera-only refinement remain near Raw. Parameter TCO achieves the lowest Completion error and highest normal consistency; depth/closure gives the lowest Accuracy error. This ordering persists at both 30 and 60 dense steps (Table~\ref{tab:configuration}b), linking reconstruction gains to the correction variables and the way the camera prior is imposed (Appendix~T.4).

The prior objective also matters across systems. On ETH3D, native prior-plus-closure yields Accuracy/Completion errors of $0.3248/0.3558$\,m against Raw $0.3155/0.3469$\,m; TCO reduces its own baseline from $0.3250/0.3507$ to $0.1114/0.0768$\,m. Thus the native prior/closure objective does not recover the GT-guided capacity on ETH3D; the objective and readout determine how supplied information translates into surface gains (Appendix~K).

\begin{table}[t]
\centering\smalltable\setlength{\tabcolsep}{4pt}
\caption{\textbf{Rev3R refinement after TCO.} Surface errors in meters. (a) Nine scenes $\times$ three seeds; Rev3R uses 400 projected-Adam updates. Reductions are $9.99/9.30\%$, with scene-bootstrap 95\% CIs $[-1.11,22.65]/[-0.45,23.65]\%$. (b) Nine scenes, seed1701; Rev3R uses up to 80 L-BFGS-B iterations, compared with continuing the same TCO trajectory.}
\label{tab:application}
\begin{tabular}{lrrr}\toprule
Stage / experiment & Acc.$\downarrow$ & Comp.$\downarrow$ & NC$\uparrow$\\\midrule
\multicolumn{4}{l}{(a) Three seeds: projected Adam}\\
TCO (40 updates) & .02592 & .02883 & .91180\\
\quad + Rev3R (ours) & .02333 & .02615 & .91624\\\midrule
\multicolumn{4}{l}{(b) Seed1701: L-BFGS-B}\\
TCO (40 updates) & .02461 & .02943 & .91066\\
\quad + Rev3R (ours) & .02402 & .02861 & .91125\\
\quad Continue TCO to 80 updates & .02335 & .02629 & .91188\\
\bottomrule\end{tabular}
\end{table}

\noindent\paragraph*{Refinement after parameter adaptation.}
After TCO adapts the shared decoder for 40 updates, Rev3R freezes the adapted model and optimizes bounded camera-head input residuals using supplied pose and intrinsic priors. The refined cameras and unchanged depth maps produce the updated surface shown in Figure~\ref{fig:motivation}b. Across nine NeuralRGBD sequences and three seeds, surface Accuracy/Completion errors decrease by $9.99/9.30\%$, with gains on $5/9$ and $6/9$ scenes (Table~\ref{tab:application}a). The same-trajectory comparison in Table~\ref{tab:application}b gives lower errors when TCO continues to 80 updates than when Rev3R follows the 40-update result. A separate seed3401 comparison gives slightly lower errors with direct camera-prior substitution than native Adam refinement ($0.02335/0.02611$ versus $0.02342/0.02616$\,m; Table~S49). These controls distinguish improvements realizable through frozen inputs from gains obtained by changing parameters or substituting supplied geometry.

\noindent\paragraph*{Support-trained correction.}
A bounded predictor trained on GT from \texttt{cave\_2} frames 1--16 is frozen for frames 17--32. Across three seeds, depth AbsRel and pointmap RMSE improve by $44.40/23.89\%$ over Raw. Independently trained zero-feedback rules account for most of the gain; real feedback adds $1.11/1.02\%$ over their mean (Table~S48).

\section{Discussion and Conclusion}
Rev3R separates three conditions that per-output benchmarks conflate: what a frozen head can reach under bounded input corrections, which of those directions remain executable after earlier actions, and whether the corrected outputs compose in one world. Capacity is large and objective-specific—camera ATE falls by 83.07\%, yet norm-matched random actions reach at most 8.33\%—while active bounds retain only 32.23\% of the free joint margin at a fixed-first base. Compatibility is not implied by either: the tuple that improves all five task errors raises closure RMSE to 2.63$\times$ Raw.

The composition law explains why. Private scores quotient out nuisance transformations, and independent quotients need not share a representative. Pairwise coefficients are negative in 13/13 ETH3D scenes, so dense corrections cancel part of each other's closure cost, while the three-way term is small, mixed-sign, and vanishes under pure camera translation. A squared-closure penalty is blind to this at exact agreement, since its gradient vanishes there; the tangent constraint $L v=0$
is not, and along it closure grows quartically. Downstream, the choice of correction variables dominates the search budget: holding supplied cameras fixed yields 35.23/36.76\% surface gains, whereas co-optimizing the camera collapses them to 0.23/0.51\% at either 30 or 60 dense steps.

Applied after TCO40, bounded camera-input refinement reduces surface errors by 9.99/9.30\%, though continuing the same trajectory can be preferable; the operator is complementary to adaptation, and its value is tied to the parent it refines. 

\noindent\paragraph*{Limitations.}
The matched-direction comparison covers one sixteen-frame segment, scene panels evaluate surface metrics, support adaptation is trained in one environment, and the sign of composition depends on the host (0.941 for VGGT versus 1.699 for StreamVGGT). The current algorithm claim neither GT-free deployment nor cross-environment robustness. 
\FloatBarrier
\label{main-content-end}
\clearpage
\section*{LLM Usage Statement}
Claude and OpenAI Codex assisted writing, literature searches, mathematical checks, figures, code, and experiment analysis. The authors retain responsibility for scientific claims and final approval.

\end{document}